\documentclass{article}
\usepackage[preprint]{neurips_2026}
\usepackage[utf8]{inputenc}
\usepackage[T1]{fontenc}

\usepackage{amsmath,amssymb}
\usepackage{booktabs,graphicx}
\usepackage{microtype}
\usepackage{xcolor}
\usepackage{url}
\usepackage{hyperref}
\definecolor{linkblue}{HTML}{1B527D}
\hypersetup{
  colorlinks=true,linkcolor=linkblue,citecolor=linkblue,urlcolor=linkblue,
  pdftitle={Beyond the Sampling Frontier: From Evolutionary Discoveries to Generalizable Capability},
  pdfauthor={Mian Wu, Harman Singh, Boxue Yang, Kurt Keutzer, Aviral Kumar, Sewon Min}
}
\newcommand{\method}{ESI-Search}
\newcommand{\bonsft}{BoN-SFT}
\newcommand{\sesft}{ESI-SFT}

\title{Beyond the Sampling Frontier:\\
  {\fontsize{15}{18}\selectfont From Evolutionary Discoveries to Generalizable Capability}}
\author{%
    \textbf{Mian Wu}\textsuperscript{*,1} \quad
    \textbf{Harman Singh}\textsuperscript{*,2} \quad
    \textbf{Boxue Yang}\textsuperscript{*} \\[0.15em]
    \textbf{Kurt Keutzer}\textsuperscript{2} \quad
    \textbf{Aviral Kumar}\textsuperscript{3} \quad
    \textbf{Sewon Min}\textsuperscript{2} \\[0.55em]
    \textsuperscript{1}Princeton University \quad
    \textsuperscript{2}UC Berkeley \quad
    \textsuperscript{3}Carnegie Mellon University \\[0.32em]
    \textsuperscript{*}Equal contribution.
}

\makeatletter
\let\savednoticetext\@noticestring
\renewcommand{\@noticestring}{\phantom{\savednoticetext}}
\makeatother

\begin{document}
\raggedbottom
\renewcommand{\arraystretch}{1.1}
\setlength{\intextsep}{12pt plus 2pt minus 2pt}
\setlength{\textfloatsep}{14pt plus 2pt minus 2pt}
\maketitle
\begin{abstract}
Evolutionary search guided by verifiers can discover solutions to complex problems where standard sampling fails, but its benefits are typically transient and confined to inference-time execution on individual instances. We investigate whether this evolutionary process can be amortized—specifically, whether fine-tuning on solutions discovered by evolution enables cross-problem transfer to unseen hard tasks under direct generation. We first show that evolutionary search provides the greatest advantage on hard problems at the ``sampling frontier'' (i.e. problems unsolved with naive sampling) finding correct solutions for 79.4\% of frontier problems compared to 51.4\% with compute-matched independent sampling. We then train the base model solely on standalone verified solutions from each method, discarding all search traces and verifiers.
On 357 held-out hard problems, the model trained on evolutionary discoveries achieves 1.09\% pass@1 and solves 29 problems within 16 attempts, compared with 21 for sampling-based self-training and 20 for the base model.
All three models generate programs directly, without test-time search or execution feedback.
These results show that evolution provides transferable training experience, expanding capability beyond standard self-training.

\end{abstract}

\section{Introduction}
\label{sec:intro}

Inference-time scaling improves large language model (LLM) reasoning without updating parameters, ranging from repeated sampling to structured search~\citep{snell2024scaling,brown2024monkeys}.
Evolutionary search pushes this reach furthest: guided by verification signals, it selects, revises, and recombines candidates to solve hard problems and discover algorithms~\citep{romera2024funsearch,novikov2025alphaevolve,lee2025mindevolution,venkatraman2025rsa}.
Yet this reach is transient: once search solves an instance, the model remains unchanged, requiring the same expensive procedure on subsequent problems.
While prior work amortizes inference compute by fine-tuning models on verified search or sampling solutions~\citep{anthony2017expert,zelikman2022star,gulcehre2023rest,singh2023restem,guan2025rstar,surina2025evotune}, standard self-training merely compresses an existing capability to make it cheaper rather than enlarging the frontier of what direct generation can solve.

The central idea of our work is that training on evolutionary discoveries can go beyond making search cheaper: solution patterns shared across problems may improve what the model solves directly.
Unlike independent sampling, evolutionary search repeatedly revises and recombines failed attempts, uncovering successful programs that the sampling baseline misses. Because training pools these discoveries across problems, fine-tuning may carry their useful patterns to unseen hard tasks where standard direct generation previously failed.
Transfer is not guaranteed, because search may produce narrow fixes that work only for the problem at hand.

We demonstrate this mechanism in competitive programming.
We first show that evolution's discovery advantage is concentrated at the \emph{sampling frontier}: problems where none of the initial $K$ samples succeeds.
These frontier cases provide no successful examples for ordinary self-training, while guided search may supply patterns useful on other problems.
On easier problems, sampling is the more efficient source of diversity, so evolution is most useful at the frontier.

Building on this insight, we selectively evolve solutions on frontier training problems, retain only the final verified programs, and fine-tune the same base model on them.
When evaluated on 357 held-out hard problems under direct generation—with no test-time search or execution feedback—the evolution-trained model solves 29 problems at pass@16, compared with 21 for sampling-based self-training and 20 for the base model.
These results show that training on evolutionary discoveries does more than copy the search process: it turns those discoveries into experience that transfers to new problems.

\textbf{Related Work on Evolutionary Search and Discovery.}
LLM-based evolutionary search improves candidates via iterative generation, selection, and revision, guided either by external evaluators \citep{romera2024funsearch,novikov2025alphaevolve} or intrinsic model signals \citep{venkatraman2025rsa,maheswaran2026squeeze,singh2026v1}. Beyond inference-time search, search--learn loops update models during optimization: EvoTune alternates evolution with fine-tuning on the same task \citep{surina2025evotune}, ThetaEvolve fine-tunes models to improve search within an evaluator-equipped scaffold \citep{wang2025thetaevolve}, and TTT-Discover adapts on the test problem \citep{yuksekgonul2026ttt}.

\section{Method: Evolutionary Self-Improvement}
\label{sec:method}

Our Evolutionary Self-Improvement (ESI) framework uses verifier feedback on a model's failed generations to discover verified programs for training.
For each problem, the base model first samples candidate programs independently.
When none is fully correct, execution provides partial feedback but no target solution.
Our search procedure, \method{}, uses this signal to evolve the model's candidates into verified programs. We then fine-tune the same base checkpoint on the final solutions to produce \sesft{}.
Thus, the verifier supplies only correctness and progress signals: no teacher model, reference solution, or search trajectory is used as a supervised target.

\textbf{Identifying the Sampling Frontier.}
For each training problem $x$, we draw $K=16$ independent programs from the base model and execute them against its test suite.
A program is \emph{verified} if it passes every test, and its partial execution progress is \(s(c)=(\#\,\text{tests passed by }c)/(\#\,\text{tests})\).
We focus evolution on the \emph{sampling frontier}, consisting of problems for which none of the initial $K$ sampled programs is verified.
These problems initially contain no correct self-generated training target, but their failed candidates often make nonzero progress.
This creates a useful setting in which the model has not solved the problem by sampling alone, while the verifier can still distinguish more promising failures from less promising ones.

\textbf{Verifier-Guided Evolution.}
We next ask whether this partial signal can turn the model's failed candidates into verified solutions.
We maintain a population of 16 programs, retaining strong partial solutions and up to two verified elites with distinct abstract syntax trees (ASTs).
Each round generates 16 children through four-parent recombination, balancing broad population-level exploration with search around a promising partial solution.
Most parent groups explore broadly, while a smaller root-guided subset shares a high-progress candidate.
When improvement continues along the current root lineage, guided groups focus more strongly on that lineage. Otherwise, they recombine the root with diverse alternatives.
The verifier indicates progress without providing edits or targets. Appendix~\ref{app:search} provides the full parent-sampling, lineage, selection, and population-update rules.

\textbf{Self-Training on Discovered Solutions.}
Evolution is useful for self-training only if its discoveries improve the model beyond the problems on which search was performed.
For each solved training problem, we therefore retain one verified final program as self-generated supervision.
Starting from fresh copies of the same base checkpoint, \bonsft{} and \sesft{} train on verified programs found by independent sampling and verifier-guided evolution, respectively, using the same optimization recipe and loss-masking policy.
Only the final code response is supervised, while the problem prompt and the model's native reasoning remain as conditioning context and are masked from the next-token loss.
Training excludes verifier feedback, parent candidates, and intermediate search trajectories.

\section{Experiments}
\label{sec:experiments}
We ask where verifier-guided evolution improves on independent sampling, whether it makes progress before full correctness, how it compares with other evolutionary strategies, and whether its discoveries transfer through self-training.
We study competitive programming, where execution objectively measures search progress and final correctness.

\textbf{Experimental Setup.}
\textit{Data and model.}
We use GPT-OSS-120B~\citep{openai2025gptoss} and a fixed competitive-programming pool assembled from APPS~\citep{hendrycks2021apps}, TACO~\citep{li2023taco}, CodeContests~\citep{li2022alphacode}, and Codeforces.
The data-discovery pool contains 6{,}469 training problems, and the main evaluation contains 357 disjoint held-out hard problems.

\textit{Search budgets and baselines.}
We compare with independent sampling, OpenEvolve, ShinkaEvolve, and AdaEvolve~\citep{sharma2025openevolve,lange2025shinkaevolve,adaevolve2026}.
In the framework comparison, evolutionary methods share the same initial population and issue the same number of primary generation requests: four rounds of 16 children per problem.
The difficulty analysis uses eight evolution rounds on the frontier and four elsewhere, together with an existing independently sampled reference pool.

\textit{Evaluation and self-training.}
For each held-out problem, every model generates 16 independent programs, from which we report pass@1, pass@8, and pass@16.
Ground-truth tests grade completed generations but never guide candidate selection, revision, or decoding during held-out evaluation.
For self-training, we retain standalone verified solutions and omit verifier feedback and the search trajectory.
Starting from the same base checkpoint, \bonsft{} and \sesft{} train on verified solutions found by independent sampling and evolution, respectively, using the same optimization recipe.
At evaluation time, all models answer held-out problems through direct generation, without evolutionary search or execution feedback.
Appendix~\ref{app:setup} gives further setup details.

\begin{figure}[!htbp]
  \centering
  \small
  \includegraphics[width=\linewidth]{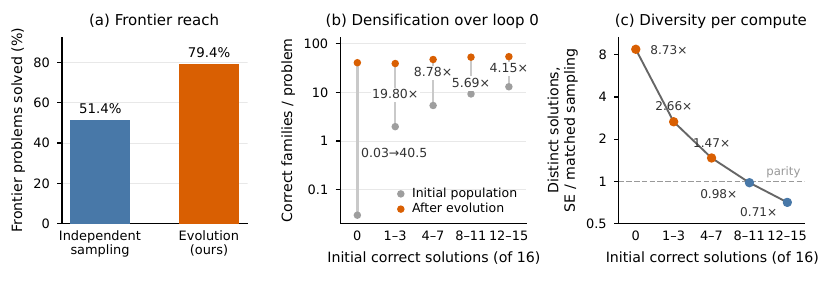}
  \caption{\textbf{Evolutionary coverage by screening difficulty.}
\textbf{(a)} On 1{,}023 frontier problems, independent sampling reaches 526 (51.4$\%$), while evolution reaches 812 (79.4$\%$).
\textbf{(b)} Number of AST-distinct verified families per problem before and after evolution, shown on a log scale. Unsolved problems contribute zero.
\textbf{(c)} The evolution-to-sampling family ratio is largest at the frontier and falls as initial sampling succeeds more often.}
  \label{fig:difficulty}
\end{figure}

\textbf{Where Does Evolution Improve Solution Discovery?}
We first ask whether evolutionary search is useful uniformly across problems or primarily where independent sampling already struggles.
This distinction matters for training-data discovery: when sampling already produces many verified solutions, additional search has less room to expand coverage, whereas problems missed by the initial screen provide no verified examples for self-training.
Figure~\ref{fig:difficulty} groups problems by initial sampling success in the original $K{=}16$ screening run.
On 1{,}023 frontier problems, evolution reaches 812 (79.4$\%$) versus 526 (51.4$\%$) with independent sampling, a 28.0-point gain.
Evolution also produces more AST-distinct verified solution families on frontier problems: relative to the recorded sampling pool, the ratio is $8.73\times$ at the frontier and falls to $0.71\times$ in the easiest bucket.
Thus, the observed coverage advantage is concentrated where successful initial samples are most sparse, motivating targeted evolutionary data discovery at the sampling frontier.

\textbf{Does Feedback-Guided Evolution Improve Search Progress?}
For problem $i$, let $G_{i,r}$ contain the candidates generated in round $r$. The best current-round progress is \(p_{i,r}=\max_{c\in G_{i,r}}s(c)\).
We report cumulative reach across rounds, progress AUC averaged across problems and rounds, and the number of AST-distinct verified solution families.

We compare search strategies on 400 problems from the sampling frontier.
All evolutionary methods use the same verifier and start from a shared round-0 population of 6,400 candidates. This population is drawn separately from the initial screening samples and solves two of the 400 problems. Each method then generates four rounds of 16 children. This setup focuses the comparison on problems for which additional search is most consequential.

Table~\ref{tab:search-dynamics} shows that \method{} continues accumulating solved problems throughout all four rounds, reaching an average of 164.5 problems across two seeds.
ShinkaEvolve reaches 132, AdaEvolve 115, OpenEvolve 102, and additional independent sampling 103.
\method{} also obtains the highest progress AUC (0.5158), compared with 0.4125--0.4498 for the other evolutionary methods.
Across these runs, the method therefore improves both exact-solution reach and partial execution progress.

Higher reach is accompanied by broader syntactic diversity.
\method{} discovers 3{,}206 AST-distinct verified solution families, compared with 674 for additional sampling and at most 2{,}578 for the other evolutionary methods.
The gain in solved problems is therefore not explained only by repeated copies of a small set of successful programs.
Appendix~\ref{app:search} describes the controller and reports additional progress statistics.

\begin{table}[!htbp]
  \small
  \caption{\textbf{Search dynamics over four rounds on 400 hard problems.}
  All methods start from the same 6,400-candidate R0 population (16 per problem), which reaches 2/400 problems and has mean cumulative-best progress $\bar p^{\max}_0=0.2557$. Cumulative reach at round $r$ counts problems solved by R0 or any round through $r$. AUC and $p_4$ use current-round progress, while $\bar p^{\max}$ is cumulative-best progress. The Families column counts AST-distinct correct solutions. Best-of-N uses the recorded sampling reference.}
  \label{tab:search-dynamics}
  \centering \footnotesize
  \setlength{\tabcolsep}{3.2pt}
  \resizebox{\linewidth}{!}{%
  \begin{tabular}{l cccc cccc}
  \toprule
  & \multicolumn{4}{c}{Cumulative reach\,$\uparrow$} & & & & \\
  \cmidrule(lr){2-5}
  Method & R1 & R2 & R3 & R4
  & AUC\,$\uparrow$
  & $p_4\,\uparrow$
  & $\bar p^{\max}_0 \rightarrow \bar p^{\max}_4\,\uparrow$
  & Families\,$\uparrow$ \\
  \midrule
  \multicolumn{9}{l}{
    \emph{Shared R0: 6,400 candidates; reach $=2$;
    $\bar p^{\max}_0=0.2557$; families $=4$}
  } \\

  Best-of-N
    & -- & -- & -- & 103
    & -- & -- & -- & 674 \\

  OpenEvolve
    & 66 & 79 & 95 & 102
    & 0.4125 & 0.4496
    & 0.2557 $\rightarrow$ 0.4722
    & 1{,}617 \\

  ShinkaEvolve
    & 84 & 104 & 121 & 132
    & 0.4179 & 0.4139
    & 0.2557 $\rightarrow$ 0.5455
    & 2{,}326 \\

  AdaEvolve
    & 69 & 90 & 105 & 115
    & 0.4498 & 0.4911
    & 0.2557 $\rightarrow$ 0.4974
    & 2{,}578 \\

  \midrule
  \method{} (ours)
    & \textbf{86} & \textbf{127} & \textbf{151.5} & \textbf{164.5}
    & \textbf{0.5158} & \textbf{0.5754}
    & \textbf{0.2557 $\rightarrow$ 0.6026}
    & \textbf{3{,}206} \\
  \bottomrule
  \end{tabular}
  }
\end{table}

\textbf{Do Evolution-Discovered Solutions Transfer after Training?}
The search results above show that evolution expands verified solution discovery and improves candidates during search.
Neither result alone establishes that the discovered solutions provide useful training signal beyond the problems on which they were found: evolution could instead produce problem-specific repairs that fail to transfer.
We therefore fine-tune the same base checkpoint on verified solutions discovered by evolution or independent sampling and evaluate the resulting models on the same 357 disjoint held-out problems.

Table~\ref{tab:sft-main} reports the results.
Self-training on independently sampled solutions changes held-out performance little: \bonsft{} solves 21 problems compared with 20 for the base model, while pass@1 changes from 0.67$\%$ to 0.65$\%$.
In contrast, \sesft{} improves every reported metric, reaching 1.09$\%$ pass@1, 5.14$\%$ pass@8, and 8.12$\%$ pass@16 and solving 29 problems.
This corresponds to nine more solved problems than the base model and eight more than \bonsft{}.

The pass@1 improvement is informative because it comes from direct generation by the trained model, without evolutionary search or execution feedback at test time.
The gains at pass@8 and pass@16 indicate that the improvement also extends to broader multi-sample coverage.
Results on the disjoint held-out set therefore indicate that evolution-discovered solutions provide useful training signal beyond the search problems.

\begin{table}[!htbp]
\caption{\textbf{Held-out direct generation} ($N{=}357$, $K{=}16$). Models use identical decoding and no test-time search or execution feedback. Solved counts problems with a correct generation.}
\label{tab:sft-main}
\centering \small
\begin{tabular}{l ccc c}
\toprule
Model & pass@1 (\%) & pass@8 (\%) & pass@16 (\%) & \#\,Solved \\
\midrule
Base            & 0.67 & 3.52 & 5.60 & 20 \\
\bonsft         & 0.65 & 3.77 & 5.88 & 21 \\
\sesft{} (ours) & \textbf{1.09} & \textbf{5.14} & \textbf{8.12} & \textbf{29} \\
\bottomrule
\end{tabular}
\end{table}

\section{Conclusion}
\label{sec:conclusion}
We presented a self-training recipe that uses verifier-guided evolution to discover verified programs at the sampling frontier and fine-tunes the same base model on them.
Evolution reaches 79.4\% of frontier problems versus 51.4\% for independent sampling.
On 357 held-out problems, \sesft{} solves 29 problems at pass@16, compared with 21 for sampling-based self-training and 20 for the base model, without test-time search or feedback.
These results show that evolution can go beyond inference-time search by producing transferable training experience at the edge of a model's capability.

\begingroup
\small
\setlength{\bibsep}{4pt plus 1pt minus 1pt}
\bibliographystyle{abbrvnat}
\bibliography{references}
\endgroup

\clearpage
\appendix
\section{Extended Related Work}
\label{app:related}

\textbf{Evolutionary Search and Search--Learn Loops.}
LLM-based evolutionary methods improve solutions by repeatedly generating,
selecting, and revising candidates. FunSearch and AlphaEvolve use external
evaluators to guide this process
\citep{romera2024funsearch,novikov2025alphaevolve}, while RSA and Squeeze Evolve
study variants that rely more heavily on signals intrinsic to the model (verifier-free evolution)
\citep{venkatraman2025rsa,maheswaran2026squeeze}. These methods primarily study
how search itself can reach better solutions. A related line also updates the
model during search. EvoTune alternates evolutionary search with fine-tuning and
evaluates the updated model by continuing optimization on the same task
\citep{surina2025evotune}. ThetaEvolve shows that such training can improve the
model's ability to search on other open-ended optimization problems, but the
model is still evaluated inside the search scaffold with the evaluator present
\citep{wang2025thetaevolve}. TTT-Discover similarly adapts the model on the test
problem itself, explicitly targeting solution of that problem rather than
generalization to other problems \citep{yuksekgonul2026ttt}. Our experiment
instead removes the search scaffold at evaluation time and asks whether
solutions discovered by evolution train a better generator on held-out problems
than solutions discovered through sampling under the same data-construction
procedure.

\textbf{Verification for Test-Time Search.}
Search can be guided by learned outcome or process verifiers
\citep{cobbe2021orm,lightman2023prm}, executable feedback
\citep{chen2022codet}, or signals produced by the model itself, such as
consensus, confidence, and explicit self-verification
\citep{wang2023selfconsistency,zheng2023judging,zhang2024genrm,sareen2025rlv}.
Pairwise self-verification has also been used directly to prune candidate
populations during evolutionary search \citep{singh2026v1}. Our use of
verification is therefore not itself a methodological contribution. We use an
execution-based verifier available on the training problems to expose solutions
that sampling fails to find, then discard both the verifier and the search
procedure. The question we study is whether those additional verified solutions
provide transferable training signal when the model is evaluated on held-out
problems with neither search nor verifier access.

  \section{Experimental Setup and Evaluation Details}
  \label{app:setup}

  \paragraph{Problem Split.}
  Training and held-out problems are separated by fixed problem IDs, and no
  held-out solution or execution feedback enters data discovery or training.
  The sampling-frontier label of a training problem is determined by the
  original $K{=}16$ screening run and is not recomputed after later search.
  Search budgets and framework adaptations are given in
  Appendix~\ref{app:search}; the difficulty buckets and the sampling
  reference used in Figure~\ref{fig:difficulty} are given in
  Appendix~\ref{app:difficulty}.

  \paragraph{Decoding and Grading.}
  Unless otherwise stated, generation uses temperature 1.0, top-$p$ 0.95,
  medium reasoning effort, and a 32{,}768-token completion cap; token costs
  are measured from recorded reasoning and final-response counts.
  Completed programs are graded by executing them against each problem's full
  test suite, using the problem's output checker where one is provided.

  \paragraph{pass@$k$.}
  For $c_i$ correct programs among $n_i=16$ independent generations on
  problem $i$, we use the unbiased estimator of \citet{chen2021codex},
  \[
    \widehat{\mathrm{pass@}k}
    =\frac{1}{N}\sum_{i=1}^{N}
    \left(1-\frac{\binom{n_i-c_i}{k}}{\binom{n_i}{k}}\right),
    \qquad k\in\{1,8,16\},
  \]
  reported as point estimates over the $N=357$ held-out problems.
  With 16 generations per problem, pass@16 equals the fraction of problems
  with at least one correct generation, so the 20, 21, and 29 solved problems
  in Table~\ref{tab:sft-main} correspond to 5.60\%, 5.88\%, and 8.12\%.

\clearpage
\section{Search Implementation and Measurements}
\label{app:search}

\paragraph{Controller.}
Each problem keeps a population of 16 candidates and forms 16 four-parent
groups per round.
Candidates are ranked by full-suite correctness, number of tests passed,
executability, timeout behavior, and a deterministic tie break; on an
unsolved problem, the highest-ranked executable candidate that passes at
least two tests is the \textsc{Root}.
When a root exists, 12 groups are sampled from the population as usual and
four are root-guided.
In \textsc{Scout} mode, each guided group pairs the shared root with a
distinct triple of inspirations drawn from the eight highest-ranked non-root
candidates.
The controller switches to \textsc{Commit} only when the root strictly
improves the best number of tests passed and is a direct descendant of the
previous root; three guided slots then reuse one fixed root--inspiration
group while the fourth remains a Scout group.
Before a correct solution exists, one fixed slot carries the strongest parent
into the next population; afterwards, up to two AST-distinct verified
solutions are retained instead.
Solved problems and problems without a root use ordinary population sampling
for all 16 groups.
Selection, gating, and population updates reuse cached execution records, so
the controller issues no model calls or executions beyond the 16 children per
round.

\paragraph{Framework Comparison.}
All frameworks run four generated rounds from the same round-0 population
with the full execution suite as verifier.
We use OpenEvolve 0.3.2 (commit \texttt{411fb59c}), ShinkaEvolve 0.0.7
(commit \texttt{9912af12}), and AdaEvolve from SkyDiscover
(commit \texttt{81e82ad5}), each through a competitive-programming adapter
that keeps the framework's native parent-selection, prompting, edit, and
archive mechanisms.
Side-model calls, generation retries, dynamic islands, and migration are
disabled so that every method issues exactly the same 25{,}600 primary
generation requests ($400$ problems $\times$ $4$ rounds $\times$ $16$
children).

\paragraph{Independent-Sampling Reference.}
The Best-of-N row in Table~\ref{tab:search-dynamics} spends the total
generation-token budget (prompt plus completion) of the four \method{} rounds
on additional independent samples for the same 400 problems, consumed in
generation order with the boundary-crossing sample retained and round 0
excluded from the budget.
Together with round 0, it solves 103/400 problems and contains 674 verified
AST families.

\paragraph{Progress Measurement.}
Let $G_{i,r}$ be the candidates newly generated for problem $i$ in round $r$
(carried-over elites excluded), with $G_{i,0}$ the shared round-0 population,
and let $s(c)$ be the fraction of problem $i$'s tests passed by candidate
$c$; tests not executed after an early failure count as failed.
Current-round progress, cumulative-best progress, and their aggregates over
the $N=400$ problems are
\[
p_{i,r}=\max_{c\in G_{i,r}} s(c),\quad
p^{\max}_{i,r}=\max_{0\le t\le r} p_{i,t},\quad
\mathrm{AUC}=\frac{1}{4N}\sum_{i=1}^{N}\sum_{r=1}^{4} p_{i,r},\quad
\bar p^{\max}_r=\frac{1}{N}\sum_{i=1}^{N} p^{\max}_{i,r}.
\]
Only $p^{\max}_{i,r}$ is monotone by construction, and AUC excludes round 0.
Family counts are cumulative over rounds 0--4 and therefore include the four
round-0 families; under a generated-rounds-only convention, OpenEvolve and
ShinkaEvolve would count 1{,}613 and 2{,}322 instead.

\paragraph{All-Child Progress.}
Best-of-16 progress can rise while most children stagnate, so
Table~\ref{tab:all-child-progress} also reports the distribution of $s(c)$
over every newly generated child of \method{}, pooling seeds A and B
(12{,}800 children per round).
Verified-correct density rises from 7.98\% to 25.43\%, and the mean pass
fraction among still-incorrect children from 0.1394 to 0.1640; the upper
quantiles saturate at one partly because the share of correct children grows.

\begin{table}[!htbp]
\centering
\small
\caption{\textbf{Progress of all newly generated \method{} children.}
``Incorrect mean'' excludes verified-correct children; the remaining
statistics use all children.
Quantiles are taken over full-suite pass fractions.}
\label{tab:all-child-progress}
\setlength{\tabcolsep}{4pt}
\begin{tabular}{lrrrrrrrr}
\toprule
Round
& Correct (\%)
& Incorrect mean
& All mean
& $Q_{10}$
& $Q_{25}$
& $Q_{50}$
& $Q_{75}$
& $Q_{90}$ \\
\midrule
R1 &  7.98 & 0.1394 & 0.2081 & 0.0000 & 0.0000 & 0.0455 & 0.1800 & 0.9800 \\
R2 & 13.50 & 0.1484 & 0.2634 & 0.0000 & 0.0000 & 0.0600 & 0.3400 & 1.0000 \\
R3 & 20.20 & 0.1583 & 0.3284 & 0.0000 & 0.0200 & 0.0800 & 0.9600 & 1.0000 \\
R4 & 25.43 & 0.1640 & 0.3766 & 0.0000 & 0.0200 & 0.1000 & 1.0000 & 1.0000 \\
\bottomrule
\end{tabular}
\end{table}

\newpage
  \section{Difficulty-Stratified Analysis}
  \label{app:difficulty}

  \paragraph{Difficulty Cohorts.}
  The original $K{=}16$ screening run partitions the 6{,}469 training
  problems into buckets of 1{,}023, 764, 728, 960, and 2{,}994 problems with
  0, 1--3, 4--7, 8--11, and 12--15 correct screening samples, respectively.
  Bucket labels are fixed by this screening run.
  The round-0 population from which evolution starts is a separate draw from
  the same base model, so 13 problems labeled 0/16 are already solved at
  round 0 (32 verified AST families); labels are not recomputed.
  The full-pool evolution run uses eight generated rounds on the 0/16 bucket
  and four on the others.

  \paragraph{Sampling Reference.}
  The independent-sampling reference in Figure~\ref{fig:difficulty} is a
  per-problem token-budgeted pool of independent samples over the same
  6{,}469 problems, distinct from the 400-problem Best-of-N reference of
  Appendix~\ref{app:search}.
  On the 0/16 bucket it contains 1{,}916.84M generation tokens, whereas the
  eight evolution rounds use 1{,}563.84M (859.26M input, 704.58M output),
  excluding round 0.

  \paragraph{AST Grouping.}
  Verified programs are grouped per problem after parsing, stripping
  docstrings and comments, and consistently renaming bound identifiers;
  programs that fail to parse fall back to a whitespace-normalized key.
  Families accumulate across rounds, with repeats counted once, so the count
  is a syntactic measure of diversity among verified implementations.

  \paragraph{Family Coverage by Bucket.}
  Table~\ref{tab:difficulty-family-ratio} compares the verified AST families
  found by the generated evolution rounds (round 0 excluded) with those in
  the sampling reference.
  The advantage concentrates on the hardest problems, $8.73\times$ on the
  0/16 bucket and $2.66\times$ on 1--3/16, approaches parity on 8--11/16, and
  falls below one on 12--15/16; over the full pool the ratio is $1.04\times$.
  Figure~\ref{fig:difficulty}(b) instead uses per-problem counts that include
  round 0: round 0 contributes 32, 1{,}503, 3{,}905, 8{,}873, and 38{,}885
  families in the five buckets, and the union with the evolution rounds
  contains 41{,}416, 29{,}756, 34{,}269, 50{,}488, and 161{,}304
  (families shared between round 0 and later rounds are counted once).

  \begin{table}[!htbp]
  \centering
  \small
  \caption{\textbf{AST-distinct verified solution families on the 6{,}469-problem
  training pool.} Evolution counts use newly generated children only;
  Sampling is the per-problem token-budgeted independent reference.}
  \label{tab:difficulty-family-ratio}
  \begin{tabular}{lrrr}
  \toprule
  Screening bucket & Evolution families & Sampling families & Ratio \\
  \midrule
  0/16     &  41{,}389 &   4{,}739 & 8.73$\times$ \\
  1--3/16  &  28{,}510 &  10{,}731 & 2.66$\times$ \\
  4--7/16  &  30{,}926 &  21{,}021 & 1.47$\times$ \\
  8--11/16 &  42{,}589 &  43{,}624 & 0.98$\times$ \\
  12--15/16& 125{,}980 & 178{,}231 & 0.71$\times$ \\
  \midrule
  All 6{,}469
  & 269{,}394 & 258{,}346 & 1.04$\times$ \\
  \bottomrule
  \end{tabular}
  \end{table}

\end{document}